\documentclass{article} 
\PassOptionsToPackage{sort}{natbib}
\usepackage{iclr2027_conference,times}
\setcitestyle{numbers,square,citesep={,}}

\usepackage{amsmath,amsfonts,bm}

\def\eqref#1{equation~\ref{#1}}

\def\1{\bm{1}}

\DeclareMathAlphabet{\mathsfit}{\encodingdefault}{\sfdefault}{m}{sl}
\SetMathAlphabet{\mathsfit}{bold}{\encodingdefault}{\sfdefault}{bx}{n}

\usepackage[hidelinks]{hyperref}
\usepackage{url}
\usepackage{graphicx}
\usepackage{pdflscape}

\usepackage{enumitem}

\title{Retrieval Layers: Fast  End-to-End Retrieval with Sparse Attention}

\author{%
  \normalfont \textbf{Rohun Agrawal}\textsuperscript{1,3}\thanks{Equal contribution.}\kern.5em%
    \thanks{Corresponding authors: \href{mailto:rohun.agrawal@columbia.edu}{rohun.agrawal@columbia.edu} and
    \href{mailto:micah.g@columbia.edu}{micah.g@columbia.edu}.}\quad
  \textbf{Hongfei Zhang}\textsuperscript{1}\footnotemark[1]\quad
  \textbf{Venkata Anoop Suhas Kumar Morisetty}\textsuperscript{1}\\
  \textbf{Kuan Heng Lin}\textsuperscript{1}\quad
  \textbf{Mihir Agarwal}\textsuperscript{1}\quad
  \textbf{Aleksander Holynski}\textsuperscript{1}\quad
  \textbf{Davis Wertheimer}\textsuperscript{2}\\
  \textbf{Naigang Wang}\textsuperscript{2}\quad
  \textbf{Pavel Izmailov}\textsuperscript{3}\quad
  \textbf{Micah Goldblum}\textsuperscript{1}\footnotemark[2]\\[5pt]
  \textsuperscript{1}Columbia University\qquad
  \textsuperscript{2}IBM\qquad
  \textsuperscript{3}New York University
}

\usepackage{booktabs}
\usepackage{makecell}

\usepackage{amssymb}
\usepackage{pifont}
\usepackage{xcolor}
\usepackage{float}
\usepackage{colortbl}
\usepackage{adjustbox}
\usepackage{titletoc}  
\newcommand{\appendixtablestyle}{\footnotesize\setlength{\tabcolsep}{3.5pt}\renewcommand{\arraystretch}{1.12}}
\newcommand{\abldefault}{\rowcolor{black!8}}

\newcommand{\cmark}{\ding{51}}
\newcommand{\xmark}{\ding{55}}
\newcommand{\pmark}{$\bm{\sim}$}

\usepackage[normalem]{ulem}
\usepackage[capitalize,noabbrev,nameinlink,sort]{cleveref}
\DeclareRobustCommand{\cut}[1]{}
\DeclareRobustCommand{\edit}[1]{{\color{black}#1}}

\usepackage{xcolor}
\definecolor{dark-blue}{rgb}{0.15,0.15,0.4}
\hypersetup{
    colorlinks=true,
    linkcolor=blue,
    filecolor=magenta,      
    urlcolor=cyan,
    citecolor=dark-blue,
    pdftitle={Retrieval Layers: Fast  End-to-End Retrieval with Sparse Attention},
    pdfpagemode=FullScreen,
}

\iclrfinalcopy

\begin{document}

\maketitle

\begin{abstract}
Language model applications commonly require handling massive amounts of external information such as when querying internal documentation, reasoning over codebases, or personalizing responses based on past user interaction history. Retrieval-augmented generation (RAG) is the dominant mechanism for grounding models in such external information. However, standard RAG frameworks are post-hoc scaffolds around the model, using a brittle lookup that cannot be trained end-to-end. Furthermore, RAG incurs significant computational overhead from prefilling large volumes of text, slowing down subsequent generation by increasing the context length.  To address these limitations, we introduce Retrieval Layers, end-to-end learnable sparse cross-attention layers that conduct fast lookup of external text in latent space, rather than prefilling retrieved text into the model’s context.  Retrieval Layers can be integrated into existing language models with minor post-training cost.  We insert a Retrieval Layer into an off-the-shelf Qwen3-4B model and fine-tune it with custom SFT and RL datasets to produce ReLay-LM. \cut{On challenging multi-hop QA benchmarks, Retrieval Layers outperform original and task-trained RAG baselines while significantly reducing prefill cost.}\edit{On challenging multi-hop QA benchmarks, ReLay-LM achieves higher accuracy than vanilla and post-trained RAG while reducing per-query time to first token by more than a factor of 3.} We also show \edit{strong} performance \cut{beyond the baselines' Pareto frontier}on long conversation recall and demonstrate that Retrieval Layers can extend needle-in-a-haystack retrieval to 32M tokens.\footnote{We release all \href{https://github.com/rohunagrawal/retrieval-layers}{code}, \href{https://huggingface.co/collections/ragrawal36/retrieval-layers}{data}, and \href{https://huggingface.co/ragrawal36/relay-lm}{checkpoints}.}
\end{abstract}

{\centering\href{https://micah-lab-columbia.github.io/retrieval-layers/}{\textbf{\texttt{micah-lab-columbia.github.io/retrieval-layers/}}}\par}

\section{Introduction}

Large language models (LLMs) increasingly reason over large, evolving
corpora of information, including internal documentation, codebases, and user interaction
histories. These corpora can exceed an LLM's context window or change too frequently for fine-tuning to keep a model's parameters  up to date~\citep{gao2024retrievalaugmentedgenerationlargelanguage}. Currently, retrieval-augmented generation (RAG)~\citep{rag} is the dominant approach for filling this gap. RAG retrieves a subset of the corpus that is relevant to a query and concatenates the retrieved text to the LLM's context. The LLM must then compute keys and values of all the concatenated text for use in subsequent generation. 
This prefilling process incurs an expensive quadratic attention cost. Furthermore, this large addition to the key-value (KV) cache increases peak memory usage and slows down the generation of future tokens.

In agentic settings, where the LLM must keep track of the conversation, tool traces, and intermediate reasoning, concatenating retrieved tokens only further exacerbates the issue of limited context sizes~\citep{memgpt}. 
The prefill cost of RAG is also particularly apparent in multi-hop reasoning, where the LLM must sequentially retrieve evidence from many documents to answer a query, often accumulating a large volume of tokens into its context~\citep{yang-etal-2018-hotpotqa}.

\begin{figure}[t]
\centering
\includegraphics{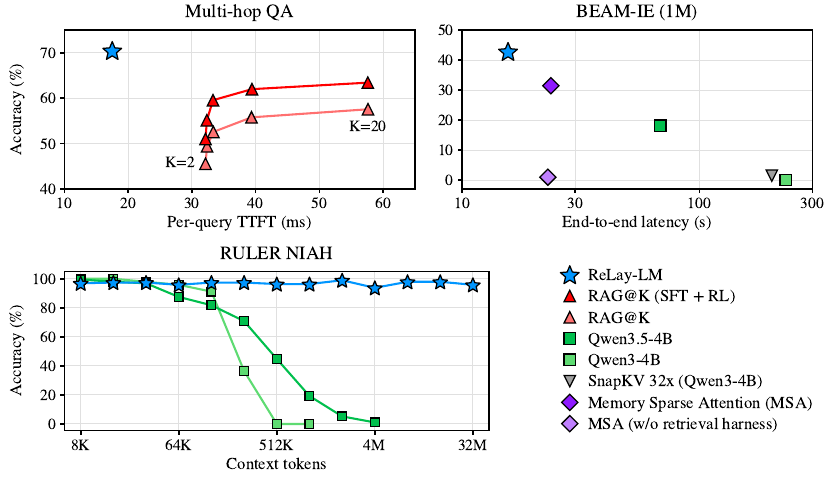}
\caption{\textbf{ReLay-LM achieves superior performance on multi-hop QA, long conversation fact recall, and needle-in-a-haystack tasks.} \textbf{(Top left)} Average multi-hop QA accuracy across HotpotQA~\citep{yang-etal-2018-hotpotqa}, MuSiQue~\citep{trivedi-etal-2022-musique}, and 2WikiMultihopQA~\citep{ho-etal-2020-constructing} against per-query TTFT. By avoiding document prefill, ReLay-LM Pareto-dominates RAG under comparable training setups. \textbf{(Top right)} BEAM information extraction (BEAM-IE) \citep{tavakoli2026beyond} accuracy on the 1M-token split against end-to-end latency. ReLay-LM, post-trained from Qwen3-4B, achieves superior performance on both axes compared to parameter-matched dense, compressed, hybrid, and sparse attention baselines. \textbf{(Bottom left)} Mean accuracy across RULER \citep{hsieh2024ruler} needle-in-a-haystack tasks against context length. ReLay-LM successfully retrieves needles up to context lengths of 32M using only two H100s. Full results are reported in \Cref{app:res-multihop,app:res-beam,app:res-ruler}.}
\label{fig:multihop}
\end{figure}

RAG faces an accuracy-efficiency tradeoff. On the one hand, we can retrieve more information to improve recall, but on the other hand, retrieving more incurs the quadratically increasing prefill cost \citep{taguchi-etal-2025-efficient}.  Traditionally, this tradeoff has been addressed by improving the quality of the retrieval pipeline to achieve high recall while retrieving fewer documents. In most RAG deployments, the retrieval pipeline uses an embedding model to perform top-$k$ embedding-based search between the query and a corpus of passages~\citep{karpukhin-etal-2020-dpr}. Typically, the embedding model is trained independently of the LLM that uses the retrieved passages. This post-hoc application may lead to incompatibility between the retrieval process and the LLM's reasoning~\citep{randl2026quantifyingretrievergeneratoralignmentrag}. In principle, an end-to-end differentiable retrieval system could allow optimizing the LLM and retrieval system jointly, given adequate data and compute. Most retrieval pipelines are not end-to-end differentiable because gradients cannot flow backward through the text of the retrieved passages that are concatenated to the LLM's context. Previous work on training the retrieval process end-to-end, such as REALM~\citep{realm}, Atlas~\citep{atlas}, and ImpRAG~\citep{imprag}, can require jointly pretraining the LLM and encoder models and densely attend to passages retrieved from a single round of retrieval. Not only are some of these approaches impractical for modern pretraining procedures, but the cost of dense attention also limits the number of documents the model can efficiently access during generation. A recent attempt, Memory Sparse Attention (MSA)~\citep{chen2026msamemorysparseattention}, uses sparse attention over compressed document latent embeddings to retrieve passages, but still mostly relies on prefilling retrieved passages into the context.

To address the accuracy-efficiency tradeoff and non-differentiability of RAG, we introduce \emph{Retrieval Layers}, sparse attention layers that cross-attend to a KV bank produced by an end-to-end learned encoder. Retrieval Layers offer the following advantages over existing retrieval systems:
\begin{itemize}[leftmargin=*]
    \item \textbf{End-to-end retrieval training.}\quad The Retrieval Layer encoder can be jointly trained with the LLM, allowing us to directly optimize for better document-grounded QA performance. During SFT, we introduce a document-access loss to further encourage strong retrieval. We find that end-to-end training increases the gains of RL. 
    
    \item \textbf{Fast and memory-efficient.}\quad Retrieval Layers avoid the document-prefilling cost of RAG and reduce the document KV cache size while adding minimal inference overhead.
    We can pre-compute the KV bank offline for all the documents of a corpus and eliminate the need to prefill retrieved documents alongside their queries. The sparse top-$k$ attention ensures low inference overhead by taking advantage of fast approximate nearest neighbor search algorithms. Furthermore, we employ only a single Retrieval Layer, significantly reducing the required document KV cache size.

    \item \textbf{Easy integration into existing models.}\quad Retrieval Layers can be inserted into any model, in principle even non-language models, without modifying other parts of the architecture.  We propose a lightweight post-training recipe that aims to preserve the reasoning ability of an existing reasoning model.
\end{itemize}

We call a model that is post-trained with a Retrieval Layer a \emph{Retrieval Layer Language Model (ReLay-LM)}. On challenging multi-hop QA tasks, pre-computing the corpus KV bank allows ReLay-LM to Pareto-dominate RAG in terms of accuracy against per-query time to first token (TTFT). ReLay-LM's strong retrieval ability also extends beyond document-grounded QA to long-context conversation recall. On the information extraction subset of BEAM 1M \citep{tavakoli2026beyond}, ReLay-LM, which is post-trained from Qwen3-4B, achieves higher accuracy and lower end-to-end latency than MSA, Qwen3-4B, and Qwen3.5-4B. Moreover, we introduce \emph{ReLay Harness} as an agent memory framework for  continuous conversations that uses the Retrieval Layer as an alternative to context compaction. Compared to Claude Code's compaction harness, ReLay Harness spends significantly less time updating the conversation memory while maintaining lower per-turn NLL on BEAM 1M conversations.

\begin{figure}[t]
\centering
\includegraphics[width=\linewidth]{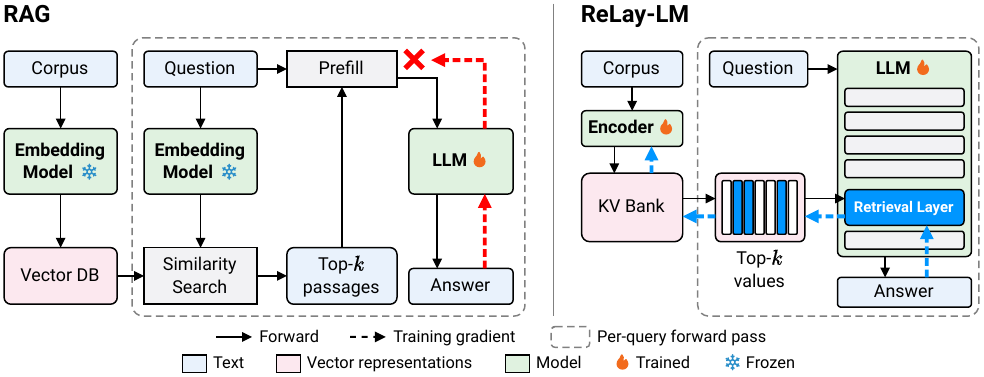}
\caption{\textbf{ReLay-LM replaces RAG's slow and memory-intensive prefill with fast and end-to-end learnable top-$k$ attention.} At inference, both methods encode the corpus once. RAG embeds each question, retrieves the top-$k$ passages, and prefills their tokens with the question. ReLay-LM passes only the question to the LLM. At each token, the Retrieval Layer attends to selected entries in the shared KV bank. During training, gradients (dashed arrows) stop at the discrete passage tokens in RAG but reach the encoder through the KV bank in ReLay-LM.}
\label{fig:retrieval-comparison}
\end{figure}

\section{Related Work}

Systems that couple LLMs with large corpora must balance the size of the corpus they can handle, the per-query cost of prefilling retrieved information, the memory demands of excessively adding to the KV cache, whether the retrieval process is learned end-to-end, the frequency at which information is retrieved, and the efficiency of attending to that retrieved information. \Cref{tab:memory_comparison} compares how existing methods handle each.

\newif\ifshowrelatededits
\showrelatededitstrue
\ifshowrelatededits
  \newcommand{\rwadd}[1]{\textcolor{red}{#1}}
  \newcommand{\rwdel}[1]{{\color{black!65}\sout{#1}}}
\else
  \newcommand{\rwadd}[1]{#1}
  \newcommand{\rwdel}[1]{\ignorespaces}
\fi
\subsection{Retrieval-Augmented Generation}
\suppressfloats[t] 
Conventional in-context RAG~\citep{gao2024retrievalaugmentedgenerationlargelanguage} retrieves the top-$k$ passages from a large corpus and places them in the LLM's context, so retrieving more passages can improve recall but also increases the quadratic prefill cost. Developments that raise recall at a fixed retrieval budget include improved passage embeddings~\citep{karpukhin-etal-2020-dpr,colbert,neelakantan2022textcodeembeddingscontrastive} and reranking~\citep{reranking}. Multi-hop questions~\citep{yang-etal-2018-hotpotqa} make this tradeoff harder. Agentic methods interleave reasoning with retrieval~\citep{trivedi-etal-2023-interleaving,jin2025searchr}, and graph-based methods traverse links between passages~\citep{gutierrez2024hipporag,han2025retrievalaugmentedgenerationgraphsgraphrag}, but both add costly retrieval rounds and prefill more text.
To reduce this prefill cost, RETRO~\citep{retro}, CEPE~\citep{cepe}, and DecoupledRAG~\citep{decoupledrag} use cross-attention to read encoded passages. These methods still attend densely to the retrieved representations and keep the passage retriever fixed.

\begin{table}[t]
\centering
\edit{%
\fontsize{8}{10}\selectfont
\setlength{\tabcolsep}{1.5pt}
\setlength{\aboverulesep}{1.5pt}
\setlength{\belowrulesep}{1.5pt}
\renewcommand{\arraystretch}{1.0}
\begin{tabular*}{\linewidth}{@{\extracolsep{\fill}}lcccccc@{}}
\toprule
\textbf{Category} &
\makecell{\textbf{External}\\\textbf{corpus}} &
\makecell{\textbf{No document}\\\textbf{prefill}} &
\makecell{\textbf{Reduced}\\\textbf{KV cache}} &
\makecell{\textbf{Jointly trained}\\\textbf{retrieval}} &
\makecell{\textbf{Per-token}\\\textbf{lookup}} &
\makecell{\textbf{Sparse}\\\textbf{attention}} \\
\midrule
RAG Variants~\citep{gao2024retrievalaugmentedgenerationlargelanguage,taguchi-etal-2025-efficient,trivedi-etal-2023-interleaving,jin2025searchr,gutierrez2024hipporag,han2025retrievalaugmentedgenerationgraphsgraphrag,radit,karpukhin-etal-2020-dpr}
    & \cmark & \xmark & \xmark & \xmark & \xmark & \xmark \\
End-to-End RAG~\citep{rag,realm,atlas,imprag}
    & \cmark & \xmark & \pmark & \cmark & \xmark & \xmark \\
Cross-Attention RAG~\citep{retro,cepe,decoupledrag}
    & \cmark & \cmark & \pmark & \xmark & \xmark & \xmark \\
Memory Layers~\citep{lample2019productkeys,berges2024memorylayersscale}
    & \xmark & \cmark & \cmark & \cmark & \cmark & \cmark \\
External Memory Models~\citep{chen2026msamemorysparseattention,longmem}
    & \cmark & \pmark & \cmark & \pmark & \pmark & \cmark \\
KV Cache Compression~\citep{snapkv,kim2025kvzip}
    & \xmark & \pmark & \cmark & \xmark & \xmark & \xmark \\
Recurrent Models~\citep{gu2024mamba,linear-attention-pmlr-v119-katharopoulos20a}
    & \xmark & \xmark & \cmark & \xmark & \xmark & \xmark \\
\midrule
\textbf{ReLay-LM} (ours)
    & \cmark & \cmark & \cmark & \cmark & \cmark & \cmark \\
\bottomrule
\end{tabular*}%
}
\setlength{\abovecaptionskip}{1pt}
\caption{\small\edit{\textbf{Comparison of retrieval, memory, and long-context methods.} Within each category, \cmark~denotes that methods hold the property consistently, \pmark~denotes that only some hold that property, and \xmark~denotes that none hold that property.}}
\label{tab:memory_comparison}
\end{table}
\subsection{End-to-End Learned Retrieval}

In most RAG systems, passages are selected by a top-$k$ operation and inserted into the LLM's context as discrete tokens. Thus, the LLM's generation loss cannot backpropagate
through the prefilled passages to jointly train the passage embedding model with the LLM. In this case, fine-tuning the LLM to improve retrieval quality reduces to optimizing the retrieval query. Search-R1 trains the LLM to generate better queries for a fixed retriever~\citep{jin2025searchr}. RA-DIT~\citep{radit} adapts an existing LLM and its retriever, but in two separate stages: it first fine-tunes the LLM to use retrieved passages placed in its context, then fine-tunes only the retriever's query encoder toward the passages that the LLM prefers. The retriever therefore learns from the LLM's preferences rather than from its generation loss. A denser training signal can lead to better compatibility between the retrieval process and the LLM's reasoning and allow us to directly optimize for better QA performance.

The original RAG work~\citep{rag} and REALM~\citep{realm} train their retrievers end-to-end by treating the retrieved document as a latent variable and marginalizing over the top-$k$ candidates. However, marginalizing over the candidate passages incurs the computational cost of evaluating the LLM for each retrieved passage. Atlas~\citep{atlas} jointly trains a retriever with a Fusion-in-Decoder model that processes documents independently. REALM and Atlas conduct expensive continued pretraining of the language model together with its retrieval components. ReLay-LM instead adds a Retrieval
Layer to an off-the-shelf LLM with intentionally lightweight SFT and RL procedures. ImpRAG~\citep{imprag} jointly trains a single LLM as both retriever and reader: its lower layers embed the query and the passages for retrieval, and its middle layers cross-attend to the retrieved passages, which are re-encoded for each query. However, ImpRAG, like the original RAG work and Atlas, performs only one round of retrieval and densely attends to the retrieved passages. This can hinder multi-hop reasoning and limit
the number of documents these models can read without slowing decoding. ReLay-LM uses a top-\(k\) lookup to sparsely attend to large corpora, allowing it to efficiently switch between reading different documents across the entire corpus.

This sparse top-\(k\) lookup is inspired by memory layers~\citep{lample2019productkeys,berges2024memorylayersscale}, which retrieve from trainable key-value parameters learned during pretraining.
LongMem~\citep{longmem} caches the keys and values computed by a frozen LLM and trains a side network that retrieves chunks of this cache and attends to their tokens.
Memory Sparse Attention (MSA)~\citep{chen2026msamemorysparseattention} also implements sparse attention over latent document representations end-to-end, but it mean-pools every 64 tokens of its bank, requires continued pretraining before SFT, and depends heavily on its inference-time retrieval harness, Memory Interleave. The harness appends the retrieved documents' text to the context at full prefill cost and breaks end-to-end differentiability.
Retrieval Layers keep token-level keys and values, select individual tokens at every decoding step, and never prefill retrieved text.

\subsection{Long Context}
Long-context methods aim to improve the ability of LLMs to reason over large amounts of information directly in the context. Yet these methods remain
bounded by their maximum effective context length and require the entire corpus to be prefilled
before generation. State-space~\citep{gu2024mamba} and linear-attention models~\citep{linear-attention-pmlr-v119-katharopoulos20a} compress long sequences into recurrent
states that allow for faster decoding.  KV cache compression methods summarize or prune an already prefilled context
~\citep{snapkv, kim2025kvzip}, which can increase peak memory consumption. These methods are applied post hoc rather than learned end-to-end.  Retrieval Layers instead avoid ever prefilling large amounts of retrieved information and conduct fast sparse attention over a KV bank that can grow independently of the LLM's context window.

\section{Retrieval Layers}
\label{sec:retrieval-layers}

\begin{figure}[t]
    \centering
    \includegraphics[width=\linewidth]{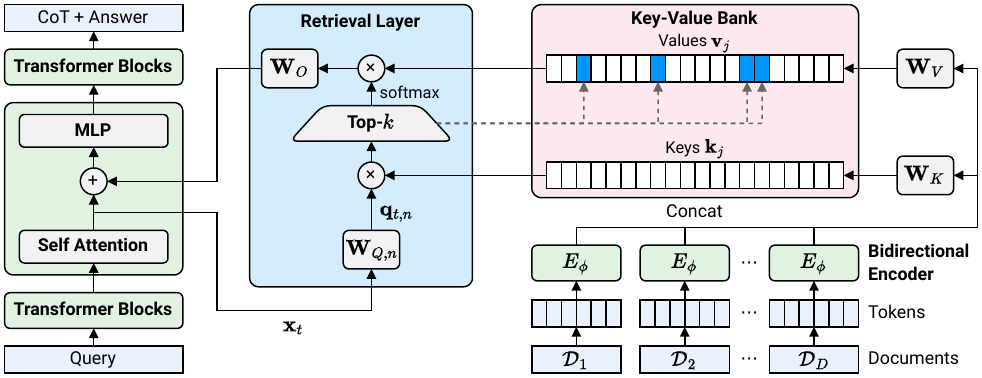}
    \caption{\textbf{ReLay-LM's architecture.} We insert a Retrieval Layer after the $35$th self-attention layer of Qwen3-4B. The bidirectional encoder encodes each document independently into key and value vectors stored in the key-value (KV) bank. The Retrieval Layer then attends to the KV bank through multi-query top-$k$ attention via a fast approximate top-$k$ search algorithm \citep{ootomo2024cagra}, with the result added to the residual stream.}
    \label{fig:relay_layer}
\end{figure}

In corpus-grounded QA, a model is given a question $q$ and a document collection $\mathcal{D}$ and must generate an answer $y$ grounded in the relevant documents of $\mathcal{D}$. ReLay-LM does this in two steps. First, a smaller bidirectional encoder maps every token of every document to a hidden state. These hidden states are concatenated into a key-value (KV) bank that is computed once per corpus and re-used across queries. Second, a Retrieval Layer inserted into the LLM sparsely attends to this bank with top-$k$ attention. The result is then added to the residual stream, and we conduct the remainder of the forward pass as usual (\Cref{sec:retrieval-architecture}).

\begin{figure}[t]
    \centering
    \includegraphics[width=\linewidth]{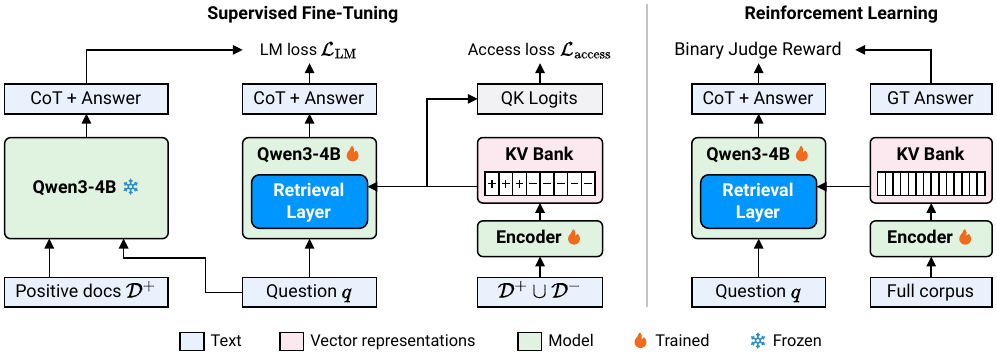}
    \caption{\textbf{SFT and RL training recipes for ReLay-LM.} (Left) To generate CoT traces and answers for SFT, we input positive documents $\mathcal{D}^+$ and questions to a frozen Qwen3-4B, keeping traces whose answers match the ground-truth (GT) answer. ReLay-LM is trained on these traces with a language-modeling loss, plus a document-access loss on the query-key (QK) logits that promotes attending to positive ($+$) over negative ($-$) document tokens in the KV bank. (Right) During RL, the KV bank holds the full corpus, and both losses are replaced by a binary reward from an LLM judge that compares the final answer with the GT answer.}
    \label{fig:training}
\end{figure}

We train ReLay-LM end-to-end in two main stages. The first is supervised fine-tuning (SFT), which teaches the model to read from the bank with the help of a document-access loss that promotes attending to the relevant documents (\Cref{sec:doc-access-loss}). SFT is followed by reinforcement learning (RL), which refines retrieval on questions that require combining several documents (\Cref{sec:training-stages}). Because the document encoder and the LLM are trained jointly, each training example must pair a question and answer with a reasoning trace, the relevant documents, and hard negatives. We construct these training examples by building custom datasets for the SFT and RL stages (\Cref{sec:training-data}). We illustrate the Retrieval Layer architecture in \Cref{fig:relay_layer} and the training recipe in \Cref{fig:training}.

\subsection{Architecture}
\label{sec:retrieval-architecture}

\paragraph{Key-value bank.} Let $\mathcal{D} = (\mathcal{D}_1, \dots, \mathcal{D}_D)$ be a document collection, where each document is a sequence of tokens $\mathcal{D}_i = (\mathbf{d}_{i,s})_{s=1}^{D_i}$. A bidirectional encoder $E_\phi$ encodes each document independently, $(\mathbf{h}_{i,s})_{s=1}^{D_i} = E_\phi(\mathcal{D}_i)$, and every token hidden state is projected into a key $\mathbf{k}_{i,s} = \mathbf{W}_K \mathbf{h}_{i,s}$ and value $\mathbf{v}_{i,s} = \mathbf{W}_V \mathbf{h}_{i,s}$. Concatenating the sequences of key-value pairs across documents gives the key-value (KV) bank
\begin{equation}
    \mathcal{B}
    = \bigoplus_{i=1}^{D} \big((\mathbf{k}_{i,s},\,\mathbf{v}_{i,s})\big)_{s=1}^{D_i}
    = \big((\mathbf{k}_j,\,\mathbf{v}_j)\big)_{j=1}^{M},
    \label{eqn:relay:bank}
\end{equation}
where $\oplus$ denotes concatenation and $M=\sum_{i=1}^{D}D_i$ is the total number of tokens over all documents. We encode each document with its own positional embedding and not with corpus-wide positional embeddings, as doing so removes the long-context degradation of RoPE~\citep{chen2023extendingcontextwindowlarge} when attending over the whole bank. Furthermore, in cases where only a subset of the corpus is used per query, the documents do not need to be re-encoded, thus reducing end-to-end latency.

\paragraph{Retrieval Layer.}
We insert the Retrieval Layer after the $\ell$-th self-attention layer. Given the residual state $\mathbf{x}_t$ at position $t$, the Retrieval Layer reads from the KV bank through multi-query top-$k$ attention. First, for each query head $n$, we compute cross-attention logits between each query vector $\mathbf{q}_{t, n}$ and each document key vector $\mathbf{k}_j$:
\begin{align}
    \mathbf{q}_{t,n} &=
    \mathrm{RMSNorm}\big( \mathbf{W}_{Q,n}\,\mathrm{RMSNorm}(\mathbf{x}_t) \big), \\
    a_{t,n,j} &= \mathbf{q}_{t,n}^{\top}\,\mathrm{RMSNorm}(\mathbf{k}_j)\,/\sqrt{d_k}, \label{eqn:relay:qk}
\end{align}
where \(d_k\) is the dimensionality of the key and query vectors.
Then, we extract the indices of the $k$ best-scoring KV bank entries and compute the weighted sum of their values per head
\begin{align}
    \mathcal{I}_{t,n} &= \operatorname*{SelectTopkIndices}_{j}\; a_{t,n,j},
 \label{eqn:relay:top_k} \\
    \mathbf{r}_{t,n} &= \textstyle\sum_{j\in\mathcal{I}_{t,n}} \operatorname{softmax}_{j\in\mathcal{I}_{t,n}}\!\left(\frac{a_{t,n,j}}{T}\right)\, \mathbf{v}_j, \label{eqn:relay:read}
\end{align}
where \(T\) is the retrieval attention temperature (\Cref{app:abl-temperature}).
Lastly, we merge the weighted sums for each head and add the result to the residual stream
\begin{align}
    \mathbf{x}_t &\leftarrow \mathbf{x}_t + \mathbf{W}_O\,[\mathbf{r}_{t,1};\dots;\mathbf{r}_{t,N}].
\end{align}
Note that although the top-$k$ selection is discrete, gradients from the language-modeling objective propagate through the attention weights and the selected key-value entries to the document encoder.

\paragraph{Approximate Nearest Neighbor (ANN) Search.}
Naively finding the top-$k$ keys requires scoring all $M$ bank entries for each query head, making search linear in the bank size. Approximate nearest neighbor (ANN) methods avoid this exhaustive scan by indexing the keys; graph-based methods connect nearby keys and traverse these links toward promising candidates, examining only a subset of the bank. This can achieve sublinear search time in practice, at the cost of approximate rather than exact top-$k$ retrieval. We use CAGRA~\citep{ootomo2024cagra}, which is designed for GPU-efficient graph construction and search.

\subsection{Training Recipe}
\label{sec:training-recipe}

\subsubsection{Data}
\label{sec:training-data}
Training the encoder and the LLM end-to-end places two demands on the model: first, finding the most relevant subset of bank tokens among potentially similar-looking text, and second, reasoning about the retrieved information to answer complex queries. 
For retrieval, it is common practice to introduce \emph{hard} negative distractors that are semantically very similar to the positive document~\citep{xiong2021hardneg}.
Each training sample is therefore a tuple $(q,\mathcal{D}^{+},\mathcal{D}^{-},c,y)$: a question, its positive documents, hard negatives, a reasoning trace, and an answer.

We collect questions, positive documents, and answers from seven existing sources. The largest is the document-grounded QA data of Nemotron~\citep{nvidia2025nvidianemotronnano2}, from which we extract the Science-QA and Diverse-QA splits. We add the training splits of MS-MARCO~\citep{bajaj2018msmarcohumangenerated}, SQuAD~\citep{rajpurkar-etal-2016-squad}, Natural Questions~\citep{kwiatkowski-etal-2019-natural}, HotpotQA~\citep{yang-etal-2018-hotpotqa}, and TriviaQA~\citep{joshi-etal-2017-triviaqa}. In total, we use 801M tokens of Chain-of-Thought (CoT) supervision and 5.09B tokens of documents. To elicit the ability to chain evidence across many documents, we also synthesize multi-hop questions. We sample relation chains as random walks over the DBpedia 2022 Wikipedia knowledge graph and attach to each hop a Wikipedia paragraph that states it. An LLM then phrases the chain as a question and gives its answer. We include additional details of our SFT dataset in \Cref{app:sft-data}.

We construct the remaining two elements of a sample ourselves. Hard negatives should be documents that a retriever would plausibly confuse with the evidence, so for every question we retrieve the top-$k$ documents with Qwen3-Embedding-0.6B~\citep{zhang2025qwen3embeddingadvancingtext} and, after de-duplication with $\mathcal{D}^{+}$, keep them as $\mathcal{D}^{-}$. Since we aim to post-train an existing LLM that is already a strong reasoning model, we must run SFT on reasoning traces that preserve the quality and style of its reasoning. These reasoning traces must also elicit the behavior of extracting important information from the positive documents and reasoning about the information to answer the question. Thus, for each $(q, \mathcal{D}^+, y)$ triple, we take the same LLM we plan to post-train and prompt it with the query and positive documents. After verifying that the predicted answer matches the positive answer $y$, we extract the Chain-of-Thought~\citep{wei2022chain} that produced the answer and save it as $c$. For the reinforcement learning stage, we use the training splits of the multi-hop datasets HotpotQA~\citep{yang-etal-2018-hotpotqa}, MuSiQue~\citep{trivedi-etal-2022-musique}, and 2WikiMultihopQA~\citep{ho-etal-2020-constructing}, whose short answers can be accurately verified by an LLM judge.

\subsubsection{Loss}
\label{sec:doc-access-loss}

We train with a cross-entropy language-modeling loss $\mathcal{L}_{\text{LM}}$  plus a document-access loss,
\begin{equation}
  \mathcal{L} = \lambda_{\text{LM}}\,\mathcal{L}_{\text{LM}} + \lambda_{\text{acc}}\,\mathcal{L}_{\text{access}} .
\end{equation}
To supplement $\mathcal{L}_{\text{LM}}$,  we take advantage of labeled positive documents to provide supervision over all the bank tokens simultaneously using a
contrastive document-access loss inspired by InfoNCE~\citep{oord2019representationlearningcontrastivepredictive}.

Consider a batch of $B$ QA samples. Sample $b$ comes with labeled relevant (positive) documents $\mathcal{D}_b^{+}$ and curated hard negatives $\mathcal{D}_b^{-}$ (\Cref{sec:training-data}). We construct a shared KV bank $\mathcal{B}$ from all positive and negative documents in the batch following Equation~(\ref{eqn:relay:bank}). For sample $b$, let $\mathcal{P}_b$ denote the set of bank indices corresponding to tokens from its positive documents $\mathcal{D}_b^{+}$. We treat all remaining entries as negatives, including those from the sample's own hard negatives and the documents of the other $B-1$ samples.

Let $a_{b,t,n,j}$ be the score between the query of head $n$ at generation position $t$ of sample $b$ and bank token $j$, taken before top-$k$ selection, and let $\mathcal{R}_b$ be the set of non-masked generation positions. The attention mass assigned to positive documents under a dense softmax over the entire KV bank is
\begin{equation}
  p^{+}_{b,t,n} \;=\;
  \frac{\sum_{j\in\mathcal{P}_b} \exp\!\big(a_{b,t,n,j}\big)}
       {\sum_{j=1}^{M} \exp\!\big(a_{b,t,n,j}\big)} ,
\end{equation}
and the document-access loss averages the negative logarithm of this mass over query heads and non-masked response tokens,
\begin{equation}
  \mathcal{L}_{\text{access}} \;=\;
  -\frac{1}{N\cdot\sum_{b}|\mathcal{R}_b|}
  \sum_{b=1}^{B}\;\sum_{t\in\mathcal{R}_b}\;\sum_{n=1}^{N}\;
  \log p^{+}_{b,t,n}.
\end{equation}
Thus, the document-access loss encourages the Retrieval Layer to assign more attention mass to positive documents.

\subsubsection{Training Stages}
\label{sec:training-stages}

We first use supervised fine-tuning (SFT) to teach the model to retrieve supporting evidence and use it in document-grounded reasoning, then use reinforcement learning (RL) to jointly refine retrieval and reasoning for answer correctness. The LLM and document encoder are initialized from existing trained models, while the Retrieval Layer that joins them is initialized from scratch. Training all the components at once would let large gradients from the fresh Retrieval Layer disturb both pretrained models. Following the staged recipe of vision-language models like LLaVA~\citep{llava}, we introduce trainable components and learning signals one at a time during SFT. This procedure is followed by reinforcement learning with verifiable rewards~\citep{shao2024deepseekmathpushinglimitsmathematical}. We employ DAPO~\citep{yu2025dapo} on the training splits of HotpotQA~\citep{yang-etal-2018-hotpotqa}, MuSiQue~\citep{trivedi-etal-2022-musique}, and 2WikiMultihopQA~\citep{ho-etal-2020-constructing}. For each benchmark, the KV bank contains its entire document corpus, so the policy learns to select evidence from the full corpus when generating reasoning and answers. The binary reward is produced by an LLM judge that only compares the final answer with the ground truth. We turn off $\mathcal{L}_{\text{access}}$ in this stage, so retrieval is shaped only by whether it leads to the correct answer. \Cref{app:training-stages} provides specific details on the training stages.

\begin{figure}[t]
\centering
\includegraphics{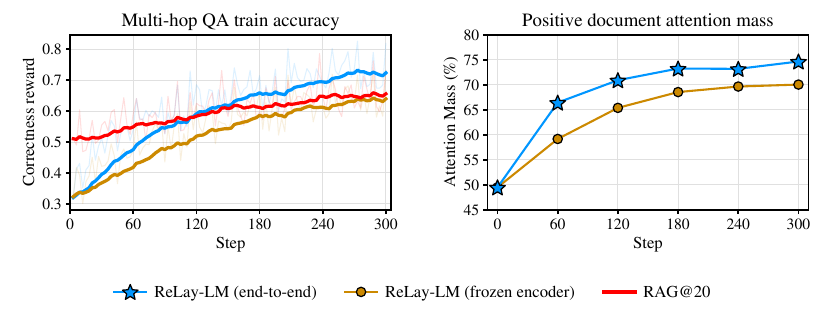}
\caption{\textbf{ReLay-LM benefits more from RL than RAG@20 and achieves better accuracy and retrieval when trained end-to-end.} (Left) Multi-hop QA correctness reward over the course of RL training. Bold lines show 64-step exponential moving averages. (Right) Percentage of attention mass on each query's positive documents under teacher forcing, averaged over the three multi-hop QA benchmarks and evaluated every 60 steps.}
\label{fig:rl-dynamics}
\end{figure}

\section{Results}
\label{sec:experiments}

We evaluate the accuracy and efficiency of ReLay-LM on tasks that require retrieving evidence from large corpora or long contexts. We study two settings: multi-hop question answering, where the model must combine evidence from several documents in a large corpus, and long-context information extraction, where an answer lies in a long conversation or document. \Cref{fig:multihop} summarizes the results. We also study the scaling of ReLay-LM's serving costs and show that ReLay-LM can be used as a memory mechanism for continuous conversations. We report architecture and training ablations in \Cref{app:ablations}.

\subsection{Experimental Setup}
\label{sec:exp-setup}

ReLay-LM initializes its LLM from Qwen3-4B~\citep{yang2025qwen3technicalreport}, with one Retrieval Layer inserted after the 35th self-attention layer, and its document encoder from Qwen3-Embedding-0.6B~\citep{zhang2025qwen3embeddingadvancingtext}. The Retrieval Layer uses four query heads, one KV head, 1,024-dimensional keys and values, and top-$64$ retrieval. See \Cref{app:implementation-setup} for details about the SFT/RL datasets, training hyperparameters, and ReLay-LM's inference procedure.

We evaluate multi-hop QA using HotpotQA~\citep{yang-etal-2018-hotpotqa}, MuSiQue~\citep{trivedi-etal-2022-musique}, and 2WikiMultihopQA~\citep{ho-etal-2020-constructing}. \edit{For each benchmark, we evaluate using the validation split.} We compare to a RAG baseline that uses Qwen3-4B with Qwen3-Embedding-0.6B as the embedding model, both as released and after training Qwen3-4B on the same SFT and RL data as ReLay-LM. See \Cref{app:rag-setup} for more details of the RAG baseline setup. For recall from long conversations, we use the information-extraction questions of BEAM~\citep{tavakoli2026beyond} at lengths varying from 128K to 1M tokens. We compare to full-context dense attention (Qwen3-4B), full-context hybrid attention (Qwen3.5-4B~\citep{qwen3.5}), KV cache compression (SnapKV~\citep{snapkv} using Qwen3-4B), and sparse attention (MSA-4B with and without its retrieval harness). For retrieval from long documents, we use the SA1–SA3 tasks of RULER~\citep{hsieh2024ruler} from 8K to 32M tokens, and compare CAGRA and exact top-$k$ retrieval against full-context Qwen3-4B and Qwen3.5-4B. See \Cref{app:beam-setup,app:ruler-setup} for more details about the long-context experimental setups. We detail the LLM judge setup in \Cref{app:judging}.

\begin{figure}[t]
\centering
\includegraphics{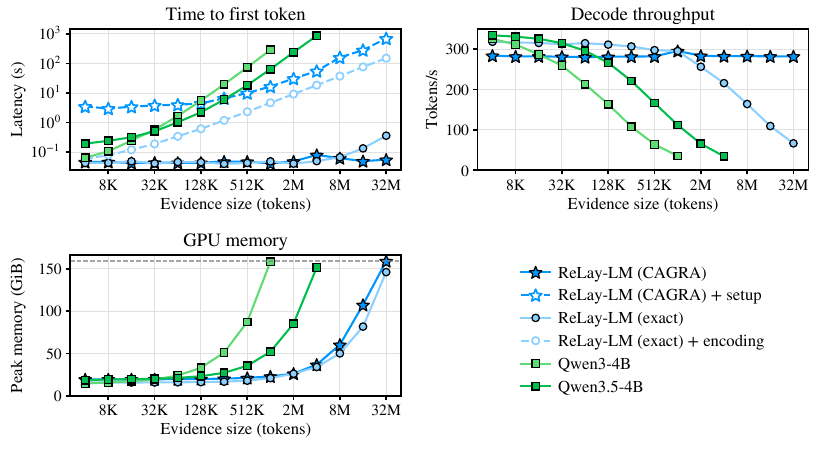}
\caption{\textbf{Superior scaling of ReLay-LM's serving costs compared to in-context baselines.} Serving cost versus evidence size: TTFT (top left), decode throughput (top right), and peak GPU memory (bottom left). Evidence is prompt tokens for full-context models and bank tokens for ReLay-LM. Dashed curves add the cost of building the bank and CAGRA \cite{ootomo2024cagra} index at request time.}
\label{fig:inference-scaling-tp2}
\end{figure}

\subsection{Multi-hop QA}
\label{sec:exp-multihop}

As shown in \Cref{fig:multihop} (top left), ReLay-LM Pareto-dominates RAG in terms of average multi-hop QA accuracy and per-query TTFT. For RAG, prefilling more retrieved documents yields diminishing accuracy gains while increasingly raising per-query TTFT.
With a pre-computed KV bank of the entire corpus, ReLay-LM prefills only the question and can use the tokens it generates at one hop to retrieve evidence for the next. Thus, ReLay-LM significantly outperforms RAG@20 under a comparable SFT/RL setup (70.49\% vs. 63.41\%) while achieving 3.29x lower TTFT. This reduction in TTFT comes at the minor cost of an 8.8\% decrease in decoding throughput due to per-token retrieval.

In \Cref{fig:rl-dynamics}, we see that ReLay-LM benefits substantially more from RL than RAG@20. After SFT and before RL, ReLay-LM underperforms RAG@20 on multi-hop QA accuracy (44.70\% vs. 54.04\%). Then, over the course of RL, ReLay-LM's training correctness reward surpasses RAG@20's, and its lead continues to widen. While RL can only teach the LLM in RAG to better utilize the retrieved documents, ReLay-LM jointly optimizes retrieval and generation using a single reward based on answer correctness. To isolate the contribution of jointly training the document encoder, we repeat RL with the encoder frozen. By the end of RL, the end-to-end trained ReLay-LM achieves a 13.11\% higher smoothed correctness reward. To investigate whether jointly training the document encoder improves retrieval, we measure the attention mass assigned to each query's positive documents as a proxy for retrieval quality. End-to-end training increases this attention mass by 6.59\% relative to freezing the encoder.







\begin{figure}[t]
\centering
\includegraphics{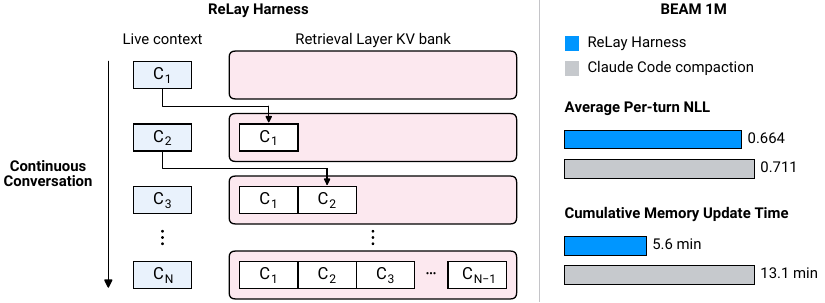}
\caption{\edit{\textbf{ReLay Harness achieves lower per-turn NLL and faster memory updates than summary compaction.} (Left) ReLay Harness encodes each context window $C_i$ to the KV bank once it is completed. (Right) Using ReLay-LM as the backbone for both methods, we compare ReLay Harness against summary compaction using Claude Code's compaction prompt. Across BEAM 1M conversations, ReLay Harness achieves lower teacher-forced negative log-likelihood (NLL) per assistant turn while spending less than half as much time updating conversation memory.}}
\label{fig:beam-harness}
\end{figure}

\subsection{Long Context}
\label{sec:exp-longcontext}

As shown in \Cref{fig:multihop} (top right), ReLay-LM Pareto-dominates all evaluated baselines in terms of BEAM-IE accuracy and end-to-end latency at 1M tokens. This advantage persists even when constructing the KV bank from scratch for each query. As conversation length increases, the accuracy of full-context methods deteriorates substantially faster than that of ReLay-LM. For example, increasing conversation length from 256K to 1M tokens reduces Qwen3.5-4B's accuracy by 39.05 percentage points, compared to only 5.71 percentage points for ReLay-LM (see \Cref{tab:beam-results}). At 1M tokens, ReLay-LM outperforms the strongest baseline, MSA-4B with its retrieval harness, by 11.43 percentage points while achieving 34\% lower end-to-end latency.

On RULER, ReLay-LM maintains nearly constant needle-in-a-haystack retrieval accuracy as context length increases from 8K to 32M tokens (\Cref{fig:multihop}, bottom left). The accuracy of both full-context baselines deteriorates rapidly as context length increases. ReLay-LM independently encodes chunks of the context into its KV bank, allowing it to retrieve information well beyond the LLM's native context window. Even at 32M tokens, ReLay-LM achieves 95.83\% accuracy using exact top-\(k\) retrieval and 92.71\% using CAGRA, requiring only two H100 GPUs.

\subsection{Inference Cost Scaling}
\label{sec:inference-scaling}

We next measure how ReLay-LM's serving cost scales with the amount of evidence, compared to placing the same evidence in the context of Qwen3-4B or Qwen3.5-4B. \Cref{fig:inference-scaling-tp2} reports TTFT, decode throughput, and peak GPU memory on two H100 GPUs as evidence grows to 32M tokens, for ReLay-LM with both exact top-$k$ search and approximate top-$k$ search with CAGRA~\citep{ootomo2024cagra}. \mbox{\Cref{app:inference-scaling}} describes the benchmark setup.

For TTFT (top left), ReLay-LM stays nearly flat across the whole range when the bank is pre-computed, since it prefills only the question, whereas full-context TTFT grows superlinearly. Qwen3.5-4B's hybrid linear attention slows this growth relative to Qwen3-4B, but its remaining full-attention layers still make prefill grow faster than linearly. When the bank must be built at request time, the TTFT of ReLay-LM with exact top-$k$ retrieval grows approximately linearly with evidence size and remains lower than that of full-context baselines at every evaluated size. CAGRA incurs additional index construction overhead, which can be amortized across multiple queries or long generations. For decode throughput (top right), exact top-$k$ search scores every bank slot at each step, so its throughput falls as the bank grows, though far more slowly than full-context decoding. Approximate search gives up some throughput on small banks but stays flat through 32M tokens. Full-context throughput drops quickly for Qwen3-4B, which attends over its entire KV cache at every step; linear attention slows, but does not stop, this decline for Qwen3.5-4B. For memory (bottom left), full-context models cache keys and values for the evidence in each of their attention layers, so Qwen3-4B runs out of memory beyond 1M tokens and Qwen3.5-4B beyond 4M tokens. ReLay-LM stores a single key and value per evidence token for one layer, so it serves up to 32M tokens on the same two GPUs.

\subsection{ReLay Harness for Continuous Conversations}
\label{sec:exp-harness}

To sustain a conversation beyond the LLM's context window, an agent needs a way to remember earlier turns. Claude Code, for example, uses context compaction to carry a summary of earlier turns into the next window. \edit{Building on ReLay-LM's strong performance on BEAM-IE (\Cref{sec:exp-longcontext}), we introduce the \emph{ReLay Harness}, which stores past turns in the Retrieval Layer's KV bank as the conversation unfolds. When the context window reaches Qwen3-4B's native maximum context length, ReLay-LM finishes the current turn, encodes the window, and appends its keys and values to the bank (\Cref{fig:beam-harness}, left). The conversation continues in a fresh window. At each decoding step, ReLay-LM can use the user's question and its reply so far to retrieve relevant details from any earlier window.}

We compare ReLay-LM using the ReLay Harness against ReLay-LM with an empty KV bank using Claude Code's compaction prompt and harness. For each method, we step through the reference conversations in BEAM 1M, computing the mean negative log-likelihood (NLL) per token of each assistant turn and updating the conversation memory accordingly. For the ReLay Harness, updating the memory includes encoding the completed context window and rebuilding the CAGRA index. For Claude Code's compaction harness, memory updates include running the summarization prompt. As shown in \Cref{fig:beam-harness} (right), the ReLay Harness achieves lower per-turn NLL than summary compaction. On average, the ReLay Harness spends less than half as much time updating conversation memory as compaction (5.6 vs. 13.1 minutes total per conversation).

\section{Conclusion}

We introduce Retrieval Layers, which enable LLMs to retrieve information from large corpora through sparse top-$k$ attention without prefilling retrieved text. We train the document encoder, Retrieval Layer, and LLM end-to-end. On multi-hop QA, ReLay-LM Pareto-dominates vanilla and post-trained RAG in terms of accuracy and per-query TTFT. On BEAM-IE at 1M tokens, ReLay-LM achieves higher accuracy and lower end-to-end latency than all evaluated baselines. It also maintains high needle-in-a-haystack retrieval accuracy up to 32M tokens. Because retrieving at every decoding step reduces throughput, future work could let the model decide when and how much to retrieve. Multimodal encoders could also extend Retrieval Layers to images, video, and audio.

\newpage
\section*{Acknowledgments}

\edit{MG and RA received generous support from IBM. RA is also supported by the NSF Graduate Research Fellowship. This work was also supported by Google’s TPU Research Cloud (TRC) program. We thank Andrew Tang and Alex N. Wang for helpful discussions.}

\bibliography{iclr2027_conference}
\bibliographystyle{iclr2027_conference}

\clearpage
\appendix
\crefalias{section}{appendix}
\crefalias{subsection}{subappendix}

\startcontents[appendix]
\section*{Appendix}
{\setlength{\parskip}{0pt}%
\titlecontents{section}[1.6em]{\addvspace{7pt}\bfseries}{\contentslabel{1.6em}}{}{\hfill\contentspage}
\titlecontents{subsection}[4.4em]{\addvspace{1pt}}{\contentslabel{2.8em}}{}{\titlerule*[.6pc]{.}\contentspage}
\printcontents[appendix]{}{1}{\setcounter{tocdepth}{2}}}
\clearpage

\section{Additional Implementation Details}
\label{app:implementation-setup}

\subsection{Training Data}
\label{app:sft-data}

\Cref{tab:sft-data} details the data mixture we use for the SFT stage of post-training. During RL, we rotate between questions from all three multi-hop QA datasets. The corpus sizes are 1.37M tokens for HotpotQA (9,811 documents), 1.43M tokens for MuSiQue (11,656 documents), and 727,652 tokens for 2WikiMultihopQA (6,119 documents).

\begin{table}[H]
\centering
\appendixtablestyle
\caption{SFT training data composition.}
\label{tab:sft-data}
\begin{adjustbox}{max width=\linewidth}
\begin{tabular}{lrrrr}
\toprule
Source & Rows & \makecell[r]{CoT + answer\\tokens} & \makecell[r]{Document\\tokens} & \makecell[r]{Total\\tokens} \\
\midrule
Science Document QA & 400,000 & 215.97M & 1.94B & 2.16B \\
Diverse Document QA (hard-neg, think) & 400,000 & 204.56M & 2.29B & 2.49B \\
Wikipedia Multi-hop QA (custom) & 400,000 & 216.80M & 599.60M & 816.40M \\
MS-MARCO & 240,257 & 115.56M & 84.33M & 199.89M \\
TriviaQA & 28,932 & 9.20M & 89.92M & 99.12M \\
Natural Questions & 47,457 & 11.44M & 27.29M & 38.73M \\
SQuAD & 41,862 & 17.04M & 35.75M & 52.79M \\
HotpotQA & 41,492 & 10.04M & 23.28M & 33.32M \\
\midrule
\textbf{Total} & \textbf{1,600,000} & \textbf{800.61M} & \textbf{5.09B} & \textbf{5.89B} \\
\bottomrule
\end{tabular}\end{adjustbox}
\end{table}

\subsection{Training Stages}
\label{app:training-stages}

\Cref{tab:training-stages} details the four SFT stages and the RL stage. During RL, we train LoRA adapters on the attention and MLP projections of both the encoder and LLM, together with the Retrieval Layer. The base encoder and LLM weights remain frozen. The encoder-side projections that write keys and values to the bank use the encoder learning rate. Each step samples 16 rollouts per question for 32 questions from one benchmark. DAPO uses lower and upper clipping ratios of 0.2 and 0.28 and a soft overlong penalty with a 384-token cache and weight 0.2.

\begin{table}[H]
\centering\appendixtablestyle
\caption{ReLay-LM training stages. Let $\psi$, $\phi$, and $\theta$ denote the Retrieval Layer, document encoder, and LLM parameters, respectively.}
\label{tab:training-stages}
{\setlength{\tabcolsep}{4pt}\begin{adjustbox}{max width=\linewidth}
\begin{tabular}{lccccc}
\toprule
 & \multicolumn{4}{c}{SFT} & RL \\
\cmidrule(lr){2-5}\cmidrule(lr){6-6}
 & Stage 1 & Stage 2 & Stage 3 & Stage 4 & Stage 5 \\
\midrule
Algorithm / Optimizer & \multicolumn{4}{c}{SFT / AdamW} & DAPO / AdamW \\
Steps & 5K & 5K & 5K & 85K & 300 \\
Trainable parameters & $\psi$ & $\psi,\phi$ & $\psi,\phi$ & $\psi,\phi,\theta$ & $\psi,\phi_{\mathrm{LoRA}},\theta_{\mathrm{LoRA}}$ \\
LoRA rank / $\alpha$ & \multicolumn{4}{c}{--} & 64 / 32 \\
\midrule
$\lambda_{\mathrm{LM}}$ & 0 & 0 & 1 & 1 & -- \\
$\lambda_{\mathrm{acc}}$ & 0.1 & 0.1 & 0.1 & 0.1 & 0 \\
$\psi$ Peak LR & $1\!\times\!10^{-4}$ & $1\!\times\!10^{-4}$ & $1\!\times\!10^{-4}$ & $1\!\times\!10^{-4}$ & $3\!\times\!10^{-5}$ \\
$\phi$ Peak LR & -- & $1\!\times\!10^{-5}$ & $1\!\times\!10^{-5}$ & $1\!\times\!10^{-5}$ & $1\!\times\!10^{-4}$ \\
$\theta$ Peak LR & -- & -- & -- & $1\!\times\!10^{-5}$ & $3\!\times\!10^{-5}$ \\
LR warmup steps & 500 & 500 & 500 & 8,000 & 5 \\
LR schedule & Constant & Constant & Constant & Cosine Decay to 0 & Constant \\
\midrule
Batch size & 16 & 16 & 16 & 16 & 32 \\
Rollouts per question & -- & -- & -- & -- & 16 \\
Maximum answer token length & \multicolumn{4}{c}{512} & 1,024 \\
KV bank size & \multicolumn{4}{c}{Up to 4,096 document tokens per question} & Full corpus \\
\bottomrule
\end{tabular}\end{adjustbox}}
\end{table}

\subsection{Inference}
\label{app:inference}

\paragraph{KV bank construction.}
We split the corpus for each task into chunks of at most 256 tokens and encode each chunk independently with the bidirectional document encoder. Padding is masked and excluded from the bank. For multi-hop QA, each benchmark has its own KV bank, which is built once and shared by every question. For the matched BEAM benchmark, we rebuild each conversation's KV bank for every timed request. For RULER, each question has its own KV bank.

\paragraph{Sparse Top-$k$ Lookup.}
Each of the four query heads of the Retrieval Layer selects its top-$k$ bank entries in two steps. First, CAGRA~\citep{ootomo2024cagra} searches a graph index over the bank keys and returns a set of candidates. Second, we rerank the candidates by their exact inner-product scores against the stored bank keys and keep the top $k$. The index graph is built with NN-descent at graph degree 64 (intermediate degree 128). For RULER, the index stores INT8 keys and search data, with FP32 per-row key scales and FP16 values, and uses an internal list of 2,048, width 4, and 180 random samplings. For multi-hop QA and BEAM, the index uses BF16 bank keys and values and FP16 search data, with an internal list of 256, width 14, and one random sampling. In all cases, the index uses multi-CTA search, team size 16, automatic iteration counts, and reranks 256 candidates to the top 64.

\paragraph{Serving.}
We serve ReLay-LM with a custom vLLM~\citep{kwon2023vllm} implementation of the Retrieval Layer. Multi-hop QA runs on a single H100 80GB GPU. The matched BEAM benchmark uses four H100 80GB GPUs per request. RULER runs on two H100 80GB GPUs: vLLM shards the LLM weights with standard tensor parallelism, and we shard the bank by rows. Each GPU stores a contiguous half of the bank's keys and values, with their per-row scales, and builds its own CAGRA index over that half. The Retrieval Layer's weights and queries are replicated on both GPUs, and both indices use the same INT8 quantization scale, computed as a maximum across the two GPUs. At each position, each GPU searches and reranks its own half and keeps its local top 64 entries. The GPUs then all-gather only these scores to select the global top 64 and compute the softmax over them, and each GPU computes the weighted sum of its own selected values, which is combined with an all-reduce. Generation uses temperature 0.6, top-$p$ 0.95, top-$k$ 20, and at most 4,096 output tokens.

\section{Multi-hop QA Details and Results}
\label{app:res-multihop}

\subsection{Setup}
\label{app:rag-setup}

\paragraph{RAG retrieval and prompting.}
We split each corpus into 256-token chunks, keeping at most the first four chunks of each document, as in the ReLay-LM bank, and embed every chunk once with last-token pooling. For each question, we embed the question, rank the chunks by cosine similarity, and place the top $K$ chunks in the reader's prompt as \texttt{[Document:]} blocks, followed by the question. At evaluation, we sweep $K\in\{2,3,5,10,20\}$, retrieve from the same corpora as ReLay-LM, and use the same generation settings as ReLay-LM (\Cref{app:inference}) with a 12,288-token context.

\paragraph{RAG SFT and RL.}
We fine-tune Qwen3-4B on the same SFT data as ReLay-LM (\Cref{app:sft-data}). For each sample, we place the positive chunks and the hard negatives (up to 16 chunks) into the prompt in a shuffled order, followed by the question. The target is the existing reasoning trace and answer, and the cross-entropy loss is applied to response tokens only. We train for 100K steps with a peak learning rate of $1\times10^{-5}$, 8K warmup steps, and cosine decay to zero.
All other training hyperparameters match ReLay-LM's SFT (\Cref{tab:training-stages}). Starting from the SFT checkpoint, we apply DAPO to rank-64 LoRA adapters on the reader's attention and MLP projections. RAG@20 uses the same 300-step schedule, reader learning rate, batch size, and rollout settings as ReLay-LM (\Cref{tab:training-stages}). The embedding retriever stays fixed and supplies the top 20 chunks from the benchmark corpus for the reader's prompt.

\subsection{Results}
\label{app:multihop-results}

\Cref{tab:app-multihop} compares accuracy and serving costs for ReLay-LM and the RAG variants across the multi-hop benchmarks and retrieval budgets.

\begin{table}[H]
\centering
\caption{Multi-hop QA accuracy and serving cost across reader training and retrieval budgets.}
\label{tab:app-multihop}
\scriptsize\setlength{\tabcolsep}{3pt}\renewcommand{\arraystretch}{0.85}
\setlength{\aboverulesep}{0.25ex}\setlength{\belowrulesep}{0.4ex}
\begin{tabular}{llrrr}
\toprule
Method & $K$ & \makecell[r]{Accuracy\\(\%)} & \makecell[r]{TTFT\\(ms)} & \makecell[r]{Throughput\\(tok/s)} \\
\midrule
\multicolumn{5}{l}{\textbf{HotpotQA}} \\
\midrule
Qwen3-4B RAG & 2 & $67.84 \pm 1.37$ & $31.83 \pm 0.08$ & $200.7 \pm 0.0$ \\
 & 3 & $73.05 \pm 1.03$ & $31.92 \pm 0.07$ & $200.4 \pm 0.1$ \\
 & 5 & $76.43 \pm 1.48$ & $33.02 \pm 0.20$ & $199.7 \pm 0.1$ \\
 & 10 & $81.51 \pm 0.60$ & $39.77 \pm 0.25$ & $198.1 \pm 0.1$ \\
 & 20 & $82.55 \pm 0.90$ & $60.05 \pm 0.09$ & $195.0 \pm 0.1$ \\
\cmidrule(lr){1-5}
SFT RAG & 2 & $66.93 \pm 0.98$ & $31.94 \pm 0.22$ & $201.0 \pm 0.1$ \\
 & 3 & $67.19 \pm 1.79$ & $32.18 \pm 0.06$ & $200.7 \pm 0.1$ \\
 & 5 & $72.79 \pm 0.90$ & $33.15 \pm 0.18$ & $200.1 \pm 0.1$ \\
 & 10 & $78.39 \pm 0.98$ & $39.55 \pm 0.07$ & $198.1 \pm 0.1$ \\
 & 20 & $79.04 \pm 0.23$ & $59.77 \pm 0.13$ & $195.1 \pm 0.1$ \\
\cmidrule(lr){1-5}
SFT+RL RAG & 2 & $68.36 \pm 0.68$ & $32.47 \pm 0.06$ & $202.1 \pm 0.0$ \\
 & 3 & $74.22 \pm 0.78$ & $32.69 \pm 0.11$ & $201.8 \pm 0.0$ \\
 & 5 & $79.30 \pm 1.03$ & $33.59 \pm 0.15$ & $201.1 \pm 0.0$ \\
 & 10 & $80.99 \pm 2.83$ & $40.22 \pm 0.14$ & $199.2 \pm 0.0$ \\
 & 20 & $82.94 \pm 1.48$ & $60.37 \pm 0.03$ & $196.1 \pm 0.0$ \\
\cmidrule(lr){1-5}
ReLay-LM-SFT & -- & $63.93 \pm 3.37$ & $16.96 \pm 0.29$ & $179.2 \pm 0.2$ \\
ReLay-LM & -- & $78.26 \pm 1.13$ & $18.05 \pm 0.09$ & $177.6 \pm 0.2$ \\
\midrule
\multicolumn{5}{l}{\textbf{MuSiQue}} \\
\midrule
Qwen3-4B RAG & 2 & $22.79 \pm 0.23$ & $32.09 \pm 0.20$ & $200.8 \pm 0.0$ \\
 & 3 & $27.99 \pm 1.37$ & $32.39 \pm 0.27$ & $200.5 \pm 0.0$ \\
 & 5 & $31.38 \pm 0.81$ & $33.24 \pm 0.13$ & $199.9 \pm 0.0$ \\
 & 10 & $34.64 \pm 0.23$ & $39.27 \pm 0.10$ & $198.1 \pm 0.0$ \\
 & 20 & $37.24 \pm 1.58$ & $56.37 \pm 0.10$ & $195.3 \pm 0.0$ \\
\cmidrule(lr){1-5}
SFT RAG & 2 & $23.57 \pm 0.45$ & $32.51 \pm 0.30$ & $202.2 \pm 0.1$ \\
 & 3 & $23.83 \pm 1.41$ & $32.89 \pm 0.12$ & $201.9 \pm 0.0$ \\
 & 5 & $23.96 \pm 1.26$ & $33.56 \pm 0.14$ & $201.3 \pm 0.0$ \\
 & 10 & $28.12 \pm 1.17$ & $39.68 \pm 0.16$ & $199.4 \pm 0.0$ \\
 & 20 & $27.73 \pm 2.07$ & $56.89 \pm 0.16$ & $196.7 \pm 0.0$ \\
\cmidrule(lr){1-5}
SFT+RL RAG & 2 & $28.65 \pm 0.81$ & $31.82 \pm 0.30$ & $200.5 \pm 0.0$ \\
 & 3 & $33.59 \pm 1.17$ & $32.07 \pm 0.26$ & $200.2 \pm 0.0$ \\
 & 5 & $37.37 \pm 0.60$ & $32.94 \pm 0.24$ & $199.6 \pm 0.0$ \\
 & 10 & $41.80 \pm 1.03$ & $39.35 \pm 0.09$ & $198.0 \pm 0.0$ \\
 & 20 & $42.19 \pm 1.03$ & $56.59 \pm 0.05$ & $195.2 \pm 0.1$ \\
\cmidrule(lr){1-5}
ReLay-LM-SFT & -- & $22.01 \pm 0.98$ & $18.05 \pm 0.02$ & $181.3 \pm 0.1$ \\
ReLay-LM & -- & $51.04 \pm 2.60$ & $17.04 \pm 0.16$ & $177.5 \pm 0.3$ \\
\midrule
\multicolumn{5}{l}{\textbf{2WikiMultihopQA}} \\
\midrule
Qwen3-4B RAG & 2 & $46.09 \pm 0.39$ & $32.50 \pm 0.04$ & $202.4 \pm 0.1$ \\
 & 3 & $47.14 \pm 1.93$ & $32.86 \pm 0.10$ & $202.1 \pm 0.0$ \\
 & 5 & $49.87 \pm 0.81$ & $33.84 \pm 0.12$ & $201.4 \pm 0.1$ \\
 & 10 & $51.17 \pm 2.38$ & $39.04 \pm 0.17$ & $199.8 \pm 0.0$ \\
 & 20 & $52.86 \pm 0.45$ & $56.48 \pm 0.09$ & $197.0 \pm 0.1$ \\
\cmidrule(lr){1-5}
SFT RAG & 2 & $46.35 \pm 1.26$ & $31.87 \pm 0.16$ & $200.8 \pm 0.1$ \\
 & 3 & $49.22 \pm 0.39$ & $32.17 \pm 0.20$ & $200.5 \pm 0.1$ \\
 & 5 & $47.40 \pm 1.97$ & $33.12 \pm 0.28$ & $199.8 \pm 0.1$ \\
 & 10 & $54.95 \pm 0.81$ & $38.59 \pm 0.15$ & $198.4 \pm 0.1$ \\
 & 20 & $55.34 \pm 0.81$ & $56.21 \pm 0.22$ & $195.6 \pm 0.1$ \\
\cmidrule(lr){1-5}
SFT+RL RAG & 2 & $55.99 \pm 0.90$ & $32.14 \pm 0.24$ & $201.2 \pm 0.0$ \\
 & 3 & $57.55 \pm 1.58$ & $32.31 \pm 0.10$ & $200.9 \pm 0.0$ \\
 & 5 & $61.98 \pm 0.60$ & $33.43 \pm 0.03$ & $200.3 \pm 0.0$ \\
 & 10 & $63.15 \pm 1.19$ & $38.74 \pm 0.06$ & $198.6 \pm 0.0$ \\
 & 20 & $65.10 \pm 1.26$ & $55.86 \pm 0.12$ & $195.7 \pm 0.0$ \\
\cmidrule(lr){1-5}
ReLay-LM-SFT & -- & $48.18 \pm 1.48$ & $16.45 \pm 0.07$ & $181.0 \pm 0.1$ \\
ReLay-LM & -- & $82.16 \pm 1.19$ & $17.45 \pm 0.15$ & $180.4 \pm 0.1$ \\
\midrule[\heavyrulewidth]
\multicolumn{5}{l}{\textbf{Average}} \\
\midrule
Qwen3-4B RAG & 2 & $45.57 \pm 0.57$ & $32.14 \pm 0.06$ & $201.3 \pm 0.0$ \\
 & 3 & $49.39 \pm 0.91$ & $32.39 \pm 0.05$ & $201.0 \pm 0.0$ \\
 & 5 & $52.56 \pm 0.08$ & $33.37 \pm 0.07$ & $200.4 \pm 0.0$ \\
 & 10 & $55.77 \pm 0.62$ & $39.36 \pm 0.08$ & $198.7 \pm 0.0$ \\
 & 20 & $57.55 \pm 0.91$ & $57.63 \pm 0.05$ & $195.8 \pm 0.0$ \\
\cmidrule(lr){1-5}
SFT RAG & 2 & $45.62 \pm 0.40$ & $32.11 \pm 0.07$ & $201.3 \pm 0.0$ \\
 & 3 & $46.74 \pm 0.78$ & $32.41 \pm 0.04$ & $201.0 \pm 0.0$ \\
 & 5 & $48.05 \pm 0.98$ & $33.28 \pm 0.15$ & $200.4 \pm 0.0$ \\
 & 10 & $53.82 \pm 0.98$ & $39.27 \pm 0.03$ & $198.6 \pm 0.0$ \\
 & 20 & $54.04 \pm 0.90$ & $57.63 \pm 0.15$ & $195.8 \pm 0.0$ \\
\cmidrule(lr){1-5}
SFT+RL RAG & 2 & $51.00 \pm 0.53$ & $32.14 \pm 0.18$ & $201.3 \pm 0.0$ \\
 & 3 & $55.12 \pm 0.80$ & $32.36 \pm 0.11$ & $201.0 \pm 0.0$ \\
 & 5 & $59.55 \pm 0.49$ & $33.32 \pm 0.05$ & $200.3 \pm 0.0$ \\
 & 10 & $61.98 \pm 0.98$ & $39.43 \pm 0.05$ & $198.6 \pm 0.0$ \\
 & 20 & $63.41 \pm 1.16$ & $57.61 \pm 0.04$ & $195.7 \pm 0.0$ \\
\cmidrule(lr){1-5}
ReLay-LM-SFT & -- & $44.70 \pm 1.54$ & $17.15 \pm 0.11$ & $180.5 \pm 0.1$ \\
ReLay-LM & -- & $70.49 \pm 0.89$ & $17.51 \pm 0.08$ & $178.5 \pm 0.0$ \\
\bottomrule
\end{tabular}
\end{table}

\section{BEAM Details and Results}
\label{app:res-beam}

\subsection{Setup}
\label{app:beam-setup}
\paragraph{Baselines.}
We compare ReLay-LM to three kinds of baselines. The full-context baselines are Qwen3-4B and Qwen3.5-4B, which read the entire conversation in their prompt. Both Qwen3-4B and Qwen3.5-4B extend their context with YaRN~\citep{peng2024yarn}. As a KV cache compression baseline, SnapKV~\citep{snapkv} prefills the full conversation with Qwen3-4B and then keeps $1/32$ of its KV cache, selected once over the whole input. Finally, MSA-4B is a sparse-attention baseline that retrieves from an encoded memory of the conversation. We evaluate MSA-4B with and without its retrieval harness, Memory Interleave. The harness alternates between adding retrieved documents to the context and regenerating the answer for up to four model calls. Without the harness, MSA-4B answers directly after a single retrieval. All baselines use the same sampling settings as ReLay-LM.

\paragraph{Split.}
We use BEAM's information-extraction questions because each asks for a specific fact stated somewhere in the conversation, so answering requires locating a few relevant turns within a very long input. This is the retrieval problem the Retrieval Layer is designed for, while BEAM's other categories, such as summarization and instruction following, test abilities other than retrieval.

\subsection{Results}
\label{app:beam-results}
\Cref{tab:beam-results} compares information extraction accuracy and serving costs for ReLay-LM and the baselines on BEAM conversations from 128K to 1M tokens in length. 

\begin{table}[htbp]
\centering\appendixtablestyle
\caption{BEAM information-extraction results from 128K to 1M tokens.}
\label{tab:beam-results}
{\setlength{\tabcolsep}{3pt}\begin{adjustbox}{max width=\linewidth}
\begin{tabular}{llrrrr}
\toprule
Length & Method & \makecell[r]{Accuracy\\(\%)} & \makecell[r]{TTFT\\(s)} & \makecell[r]{Decode\\(s)} & \makecell[r]{End-to-end\\(s)} \\
\midrule
128K & ReLay-LM & 47.01 & 5.267 & 4.037 & 9.304 \\
 & ReLay-LM-SFT & 38.46 & 5.280 & 8.859 & 14.139 \\
 & Qwen3-4B & 39.32 & 3.334 & 5.338 & 8.672 \\
 & Qwen3.5-4B & 53.85 & 1.613 & 10.898 & 12.511 \\
 & SnapKV 32x (Qwen3-4B) & 36.75 & 3.887 & 8.214 & 12.101 \\
 & Memory Sparse Attention (MSA) & 46.15 & 2.582 & 3.205 & 6.052 \\
 & MSA (w/o retrieval harness) & 3.42 & 2.597 & 1.828 & 4.424 \\
\midrule
256K & ReLay-LM & 48.57 & 5.969 & 5.843 & 11.813 \\
 & ReLay-LM-SFT & 35.24 & 5.969 & 6.868 & 12.838 \\
 & Qwen3-4B & 14.29 & 10.723 & 27.810 & 38.533 \\
 & Qwen3.5-4B & 57.14 & 4.020 & 13.442 & 17.461 \\
 & SnapKV 32x (Qwen3-4B) & 25.71 & 11.597 & 9.041 & 20.638 \\
 & Memory Sparse Attention (MSA) & 29.52 & 5.113 & 3.560 & 8.949 \\
 & MSA (w/o retrieval harness) & 3.33 & 5.046 & 2.460 & 7.506 \\
\midrule
512K & ReLay-LM & 47.62 & 7.524 & 5.599 & 13.122 \\
 & ReLay-LM-SFT & 32.86 & 7.546 & 7.672 & 15.218 \\
 & Qwen3-4B & 0.00 & 38.698 & 42.143 & 80.841 \\
 & Qwen3.5-4B & 32.38 & 11.830 & 18.534 & 30.364 \\
 & SnapKV 32x (Qwen3-4B) & 8.10 & 40.753 & 19.539 & 60.293 \\
 & Memory Sparse Attention (MSA) & 29.05 & 9.864 & 3.062 & 13.187 \\
 & MSA (w/o retrieval harness) & 1.90 & 9.889 & 3.270 & 13.159 \\
\midrule
1M & ReLay-LM & 42.86 & 10.067 & 5.563 & 15.630 \\
 & ReLay-LM-SFT & 30.00 & 10.678 & 8.416 & 19.094 \\
 & Qwen3-4B & 0.00 & 153.451 & 77.494 & 230.945 \\
 & Qwen3.5-4B & 18.10 & 38.620 & 29.761 & 68.380 \\
 & SnapKV 32x (Qwen3-4B) & 1.43 & 155.251 & 46.639 & 201.890 \\
 & Memory Sparse Attention (MSA) & 31.43 & 20.027 & 3.369 & 23.678 \\
 & MSA (w/o retrieval harness) & 0.95 & 20.041 & 2.962 & 23.003 \\
\bottomrule
\end{tabular}
\end{adjustbox}}
\end{table}

\section{RULER Details and Results}
\label{app:res-ruler}

\subsection{Setup}
\label{app:ruler-setup}
\paragraph{Baselines.}
We compare ReLay-LM to full-context baselines of Qwen3-4B and Qwen3.5-4B to evaluate the difference between finding a needle in a Retrieval Layer and finding it in the native KV cache. Both full-context baselines use YaRN~\citep{peng2024yarn} for context extension.

\subsection{Results}
\label{app:ruler-results}
\Cref{tab:ruler-n64-decode-adjusted} reports mean RULER accuracy across SA1--SA3 for each method and context length from 8K to 32M tokens.

\begin{table}[H]
\centering\small
\caption{Mean RULER accuracy (\%) across SA1--SA3. OOM indicates a GPU memory limit.}
\label{tab:ruler-n64-decode-adjusted}
\setlength{\tabcolsep}{5pt}
\begin{adjustbox}{max width=\linewidth}
\begin{tabular}{lrrrr}
\toprule
Context & \shortstack{ReLay-LM\\(CAGRA)} & \shortstack{ReLay-LM\\(exact top-$k$)} & Qwen3-4B & Qwen3.5-4B \\
\midrule
8K & 96.35 & 96.88 & 100.00 & 99.48 \\
16K & 96.88 & 97.40 & 100.00 & 97.92 \\
32K & 96.35 & 97.40 & 97.92 & 96.88 \\
64K & 96.35 & 95.83 & 95.83 & 87.50 \\
128K & 97.40 & 97.40 & 91.15 & 81.77 \\
256K & 97.92 & 97.40 & 36.46 & 70.83 \\
512K & 96.35 & 96.35 & 0.00 & 44.79 \\
1M & 95.31 & 96.35 & 0.00 & 19.27 \\
2M & 98.96 & 98.96 & OOM & 5.21 \\
4M & 94.79 & 93.75 & OOM & 1.04 \\
8M & 97.92 & 97.92 & OOM & OOM \\
16M & 97.92 & 97.92 & OOM & OOM \\
32M & 92.71 & 95.83 & OOM & OOM \\
\bottomrule
\end{tabular}
\end{adjustbox}
\end{table}

\section{Inference Cost Scaling Setup}
\label{app:inference-scaling}

We benchmark inference cost on two H100 80GB GPUs with a tensor parallelism of 2 and a batch size of 1. Evidence consists of random token sequences ranging from 4K to 32M tokens. Each request generates 128 tokens using greedy decoding. ReLay-LM receives a 128-token prompt and accesses the evidence through its KV bank; full-context baselines receive the evidence in their prompts. We compare exact retrieval and CAGRA search.

We measure TTFT from request submission to the first generated token, decoding throughput over the remaining 127 token intervals, and peak memory summed across both GPUs, including bank and index construction. Solid curves assume a pre-computed bank, and dashed curves include evidence preparation at request time, all reported as medians.

\section{Ablations}
\label{app:ablations}
\raggedbottom

\subsection{Setup}
\label{app:abl-protocol}
\label{app:abl-setup}

\textbf{Training ablations.} The default is the ReLay-LM architecture of \Cref{sec:exp-setup}, with the Retrieval Layer at layer 34 (layers are 0-indexed, so this is the 35th of Qwen3-4B's 36 layers). To afford several training seeds, we shorten SFT from 100K to 10K steps and skip RL. The four stages of \Cref{tab:training-stages} run for 1K, 1K, 1K, and 7K steps, with 100 warmup steps per stage. Other hyperparameters (such as learning rates) and the trainable parameters match the default setup.

\textbf{Table metrics.} Accuracy is judge accuracy averaged over HotpotQA, 2WikiMultihopQA, and MuSiQue. Positive mass is the fraction of retrieval attention assigned to positive documents, averaged over the same benchmarks.

\textbf{Training seeds.} For training ablations, we report the mean $\pm$ sample standard deviation across three training seeds unless otherwise noted.

\subsection{Retrieval Layer Position}
\label{app:abl-depth}

\begin{figure}[H]
\centering
\includegraphics{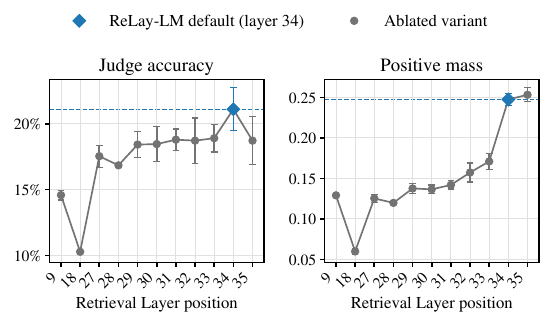}
\caption{Effect of Retrieval Layer position on multi-hop QA accuracy (left) and positive-document attention mass (right).}
\label{fig:app-depth}
\end{figure}

Layer 34 is the best of the eleven positions we test (\Cref{fig:app-depth} and \Cref{tab:app-depth}). It outperforms every other layer by 2.2--10.8 percentage points in accuracy. Positive attention mass generally increases with depth and peaks at layers 34 and 35. One possible interpretation is that later hidden states encode more of the computation over the question and preceding reasoning, allowing the Retrieval Layer to form more selective queries. We observe that layer 35 achieves similar retrieval quality to layer 34 but lower answer accuracy. Inserting at layer 34 leaves an additional Transformer block to integrate the retrieved evidence before prediction. We believe that layer 34 strikes a balance between forming an informative retrieval query and retaining sufficient computation to use the retrieved information.

\begin{table}[H]
\centering
\caption{Effect of Retrieval Layer position (0-indexed), with all other settings fixed.}
\label{tab:app-depth}
{\appendixtablestyle
\begin{adjustbox}{max width=\linewidth}
\begin{tabular}{lrr}
\toprule
Layer & Accuracy (\%) & Positive mass \\
\midrule
9 & $14.6 \pm 0.4$ & $0.129 \pm 0.001$ \\
18 & $10.3 \pm 0.2$ & $0.060 \pm 0.003$ \\
27 & $17.5 \pm 0.8$ & $0.125 \pm 0.005$ \\
28 & $16.8 \pm 0.2$ & $0.120 \pm 0.002$ \\
29 & $18.4 \pm 1.0$ & $0.138 \pm 0.007$ \\
30 & $18.5 \pm 1.3$ & $0.137 \pm 0.005$ \\
31 & $18.8 \pm 0.8$ & $0.142 \pm 0.005$ \\
32 & $18.7 \pm 1.7$ & $0.157 \pm 0.012$ \\
33 & $18.9 \pm 1.0$ & $0.171 \pm 0.010$ \\
\abldefault 34 & $\mathbf{21.1 \pm 1.6}$ & $0.248 \pm 0.007$ \\
35 & $18.7 \pm 1.8$ & $\mathbf{0.253 \pm 0.009}$ \\
\bottomrule
\end{tabular}
\end{adjustbox}}
\end{table}

\subsection{End-to-End Training}
\label{app:abl-freezing}

\begin{figure}[H]
\centering
\includegraphics{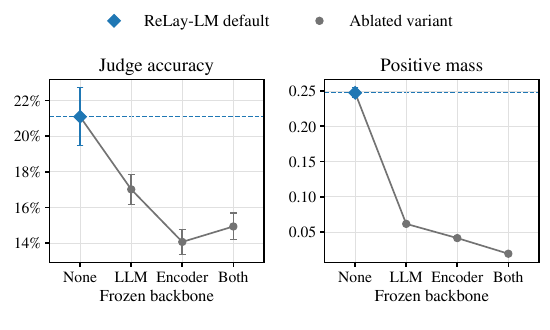}
\caption{Effect of freezing the encoder or LLM on multi-hop QA accuracy (left) and positive-document attention mass (right). The Retrieval Layer remains trainable.}
\label{fig:app-freezing}
\label{fig:app-recipe}
\end{figure}

Many prior methods freeze different components, including the retriever
in RETRO~\citep{retro} and the backbone in LongMem and
DecoupledRAG~\citep{longmem,decoupledrag}. Motivated by these different adaptation choices, we freeze components within ReLay-LM to isolate the benefit of adapting both backbones and demonstrate the advantages of training end-to-end. Freezing one or both backbones reduces accuracy by 4.1--7.0 percentage points and reduces positive mass from 0.248 to 0.019--0.062 (\Cref{fig:app-freezing} and \Cref{tab:app-freezing}). Training the Retrieval Layer alone therefore does not recover the evidence concentration achieved by jointly adapting the encoder and LLM.

\begin{table}[H]
\centering
\caption{Frozen backbone ablation.}
\label{tab:app-freezing}
\label{tab:app-recipe}
{\appendixtablestyle
\begin{adjustbox}{max width=\linewidth}
\begin{tabular}{lrr}
\toprule
Variant & Accuracy (\%) & Positive mass \\
\midrule
\abldefault Default & $\mathbf{21.1 \pm 1.6}$ & $\mathbf{0.248 \pm 0.007}$ \\
Frozen LLM & $17.0 \pm 0.8$ & $0.062 \pm 0.001$ \\
Frozen encoder & $14.1 \pm 0.7$ & $0.041 \pm 0.001$ \\
Frozen encoder + LLM & $14.9 \pm 0.8$ & $0.019 \pm 0.001$ \\
\bottomrule
\end{tabular}
\end{adjustbox}}
\end{table}

\subsection{Document-Access Loss}
\label{app:abl-access}

The document-access loss supervises which slots the Retrieval Layer retrieves (\Cref{sec:doc-access-loss}). Training stages 1--2 train with it alone at $\lambda_{\text{acc}}=0.1$. We vary its weight in stages 3--4, where it is added to $\mathcal{L}_{\text{LM}}$, and, in a separate run (``Off''), remove it from every stage.

\begin{figure}[H]
\centering
\includegraphics{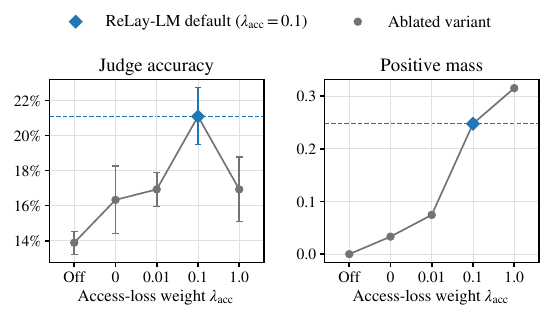}
\caption{Effect of document-access loss weight on multi-hop QA accuracy (left) and positive-document attention mass (right). Weights apply in stages 3--4; Off removes the loss from every stage.}
\label{fig:app-access}
\end{figure}

The document-access loss is needed throughout training (\Cref{fig:app-access} and \Cref{tab:app-access}). Removing it from every stage leaves positive mass below 0.001 and reduces accuracy by 7.2 percentage points. Applying it only during alignment, then setting $\lambda_{\text{acc}}=0$ in stages 3--4, reduces positive mass from 0.248 to 0.033 and accuracy by 4.8 percentage points. A weight of 0.01 also yields lower positive mass (0.075) and loses 4.2 percentage points. Increasing the weight to 1.0 raises positive mass to 0.315 but lowers answer accuracy to 16.9\%, showing that stronger evidence concentration alone does not guarantee better answers. The default weight of 0.1 gives the highest accuracy.

\begin{table}[H]
\centering
\caption{Document-access loss ablation.}
\label{tab:app-access}
{\appendixtablestyle
\begin{adjustbox}{max width=\linewidth}
\begin{tabular}{lrr}
\toprule
$\lambda_{\mathrm{acc}}$ & Accuracy (\%) & Positive mass \\
\midrule
Off & $13.9 \pm 0.7$ & $0.000 \pm 0.000$ \\
0 & $16.3 \pm 1.9$ & $0.033 \pm 0.002$ \\
0.01 & $16.9 \pm 1.0$ & $0.075 \pm 0.004$ \\
\abldefault 0.1 & $\mathbf{21.1 \pm 1.6}$ & $0.248 \pm 0.007$ \\
1.0 & $16.9 \pm 1.8$ & $\mathbf{0.315 \pm 0.001}$ \\
\bottomrule
\end{tabular}
\end{adjustbox}}
\end{table}

\subsection{Sparse versus Dense Lookup}
\label{app:abl-dense}

Encoder--decoder retrieval models such as RETRO and Atlas~\citep{retro,atlas} attend to every encoded token, whereas the Retrieval Layer reads only the top-$64$ tokens per head. We train a dense variant that does not perform top-$k$ selection. Dense retrieval loses 3.4 percentage points and assigns less attention to positive documents than the default sparse read (\Cref{tab:app-dense}). This is consistent with evidence dilution: small attention weights on many distractor tokens accumulate into substantial read mass, whereas top-$64$ selection excludes most distractors.

\begin{table}[H]
\centering
\caption{Top-64 sparse attention versus dense attention over the full bank.}
\label{tab:app-dense}
{\appendixtablestyle
\begin{adjustbox}{max width=\linewidth}
\begin{tabular}{lrr}
\toprule
Variant & Accuracy (\%) & Positive mass \\
\midrule
\abldefault Top-$64$ & $\mathbf{21.1 \pm 1.6}$ & $\mathbf{0.248 \pm 0.007}$ \\
Dense & $17.7 \pm 1.8$ & $0.167 \pm 0.010$ \\
\bottomrule
\end{tabular}
\end{adjustbox}}
\end{table}

\subsection{Training Stages}
\label{app:abl-staging}

Our training recipe aligns the Retrieval Layer (stage 1) and then the encoder (stage 2) with the access loss alone, adds $\mathcal{L}_{\text{LM}}$ in stage 3, and unfreezes the LLM in stage 4 (\Cref{tab:training-stages}). We remove each of the first three stages one at a time, giving its 1K steps to stage 4. We also train every component with both losses in a single 10K-step stage. Removing any one stage slightly lowers accuracy.

\begin{table}[H]
\centering
\caption{Effect of removing individual training stages or training all components in a single stage.}
\label{tab:app-staging}
{\appendixtablestyle
\begin{adjustbox}{max width=\linewidth}
\begin{tabular}{lrr}
\toprule
Variant & Accuracy (\%) & Positive mass \\
\midrule
\abldefault Default & $\mathbf{21.1 \pm 1.6}$ & $0.248 \pm 0.007$ \\
Single stage & $19.3 \pm 0.5$ & $0.233 \pm 0.023$ \\
No stage 1 & $19.4 \pm 1.5$ & $0.242 \pm 0.017$ \\
No stage 2 & $20.7 \pm 0.7$ & $0.252 \pm 0.002$ \\
No stage 3 & $19.9 \pm 1.1$ & $\mathbf{0.254 \pm 0.010}$ \\
\bottomrule
\end{tabular}
\end{adjustbox}}
\end{table}

\subsection{Retrieval Attention Temperature}
\label{app:abl-temperature}

Motivated by attention-temperature scaling in context-extension methods such as YaRN~\citep{peng2024yarn}, we vary the retrieval attention temperature \(T\) in Equation~(\ref{eqn:relay:read}) at inference. This changes the weights used to combine the retrieved values while leaving top-\(k\) selection unchanged. We perform a coarse sweep on the RL training dataset and find that \(T=0.75\) yields the highest average multi-hop QA accuracy.

\begin{table}[H]
\centering
\caption{Multi-hop QA accuracy with varying inference-time retrieval temperature.}
\label{tab:app-temperature}
{\appendixtablestyle
\begin{adjustbox}{max width=\linewidth}
\begin{tabular}{lr}
\toprule
$T$ & Accuracy (\%) \\
\midrule
1.0 & $74.87 \pm 0.60$ \\
0.75 & $\mathbf{75.91 \pm 0.60}$ \\
0.5 & $75.43 \pm 0.42$ \\
0.25 & $72.96 \pm 0.53$ \\
\bottomrule
\end{tabular}
\end{adjustbox}}
\end{table}

\subsection{Multiple Retrieval Layers}
\label{app:abl-multilayer}

Prior architectures such as CEPE, ImpRAG, and DecoupledRAG integrate external representations at multiple decoder layers~\citep{cepe,imprag,decoupledrag}. We test whether additional Retrieval Layers improve performance. Each added layer has its own retrieval projections and reads top 64 tokens per head, increasing model capacity and the total retrieval budget.

We find that additional retrieval capacity does not automatically translate into better retrieval or accuracy (\Cref{tab:app-multilayer}). We observe that the largest accuracy losses occur when retrieval is spread across depth, accompanied by a sharp reduction in positive mass. Under our training recipe, a single late retrieval interface is sufficient.

\begin{table}[H]
\centering
\caption{One versus multiple Retrieval Layers, each retrieving top-64 values per head.}
\label{tab:app-multilayer}
{\appendixtablestyle
\begin{adjustbox}{max width=\linewidth}
\begin{tabular}{lrr}
\toprule
Layers & Accuracy (\%) & Positive mass \\
\midrule
\abldefault 34 & $\mathbf{21.1 \pm 1.6}$ & $\mathbf{0.248 \pm 0.007}$ \\
34, 35 & $19.0 \pm 1.9$ & $0.228 \pm 0.011$ \\
33, 34, 35 & $18.4 \pm 1.5$ & $0.202 \pm 0.004$ \\
9, 18, 34 & $11.3 \pm 1.3$ & $0.067 \pm 0.004$ \\
18, 34 & $12.9 \pm 1.2$ & $0.065 \pm 0.003$ \\
\bottomrule
\end{tabular}
\end{adjustbox}}
\end{table}

\subsection{Token-Level versus Chunk-Level Retrieval}
\label{app:abl-pt256}

Motivated by chunk-level retrieval methods such as ImpRAG and DecoupledRAG~\citep{imprag,decoupledrag}, we test the efficacy of chunk-level retrieval with a chunk-level variant of ReLay-LM. We mean-pool the search keys of each 256-token chunk, select $c$ chunks per head, and attend densely to their token-level keys and values. This variant reads $256c$ values per head at each decoding step, compared with 64 for the default token-level lookup.

\Cref{tab:app-pt256} compares accuracy at each read budget. \cut{The default token-level lookup achieves the highest accuracy with the smallest read budget. Despite a much larger retrieval budget, retrieving whole chunks provides no accuracy advantage over selecting individual tokens.} \edit{Token-level lookup achieved the highest observed accuracy (21.1\%) while reading 64 values per head per decoding step. The best-performing chunk-level variant achieves 20.6\% while reading 1,024 values per head per step.}

\begin{table}[H]
\centering
\caption{Chunk-level lookup with pooled 256-token keys, followed by dense attention over the selected chunks. Retrieval budgets are per head and decoding step.}
\label{tab:app-pt256}
{\appendixtablestyle
\begin{adjustbox}{max width=\linewidth}
\begin{tabular}{lrr}
\toprule
Variant & \makecell[r]{Values retrieved\\per head} & Accuracy (\%) \\
\midrule
\abldefault Token keys and values & 64 & $\mathbf{21.1 \pm 1.6}$ \\
$c=1$ & 256 & $14.0 \pm 1.0$ \\
$c=2$ & 512 & $18.6 \pm 0.3$ \\
$c=4$ & 1,024 & $20.6 \pm 2.3$ \\
$c=5$ & 1,280 & $18.8 \pm 0.2$ \\
\bottomrule
\end{tabular}
\end{adjustbox}}
\end{table}

\section{LLM Judge Setup}
\label{app:judging}

We grade the multi-hop QA and BEAM answers with Claude Sonnet 5.5 as an LLM judge, using the same prompt and scoring rule for every method. We use the SimpleQA grading prompt~\citep{openai2024simpleqagrader}, which labels each answer as correct, incorrect, or not attempted based on semantic agreement with the reference answer, and ask the judge to return its label in a fixed format, retrying outputs that cannot be parsed. Accuracy is the fraction of all questions graded correct.

\end{document}